\documentclass[10pt]{article}
\usepackage{lwb-preprint}
\newcommand{\resfigbegin}{\begin{figure}[H]}
\newcommand{\resfigend}{\end{figure}}
\usepackage{fontawesome5}
\newcommand{\suppcodebook}{App.~\ref{supp:codebook}}
\usepackage[T1]{fontenc}
\usepackage[utf8]{inputenc}
\usepackage{microtype}
\usepackage{graphicx}
\usepackage{booktabs}
\usepackage{makecell}
\usepackage{tabularx}
\usepackage{multirow}
\usepackage{amsmath,amssymb}
\usepackage{pifont}
\usepackage{colortbl}
\usepackage{tikz}
\usetikzlibrary{arrows.meta,positioning,fit,calc,backgrounds,shapes.geometric,decorations.pathreplacing}
\usepackage[most]{tcolorbox}
\usepackage{enumitem}
\setlist{nosep,leftmargin=*}
\usepackage{caption}
\usepackage{subcaption}
\usepackage{xspace}

\newcommand{\lwb}{LiveWorldBench\xspace}
\newcommand{\rtb}{Realtime-Bench\xspace}

\newcommand{\cmark}{\ding{51}}
\newcommand{\xmark}{\textcolor{gray}{\ding{55}}}

\definecolor{ourblue}{HTML}{2A78D6}
\definecolor{ourorange}{HTML}{EB6834}
\definecolor{ink2}{HTML}{52514E}
\definecolor{prior}{HTML}{E9E8E4}
\definecolor{late}{HTML}{EB6834}
\definecolor{wrong}{HTML}{52514E}
\definecolor{hit}{HTML}{1BAF7A}

\newcommand{\pEvalPass}{3.7\xspace}
\newcommand{\nVariants}{18\xspace}

\newcommand{\pSoftPass}{8.3\xspace}

\newcommand{\pGamePass}{1.4\xspace}

\newcommand{\pRobotPass}{1.6\xspace}
\newcommand{\pAstra}{17.5\xspace}

\newcommand{\ciAstra}{10--29\xspace}
\newcommand{\sptAstra}{4.0\xspace}
\newcommand{\aNineAstra}{2\xspace}

\newcommand{\sptAstraUF}{3.0\xspace}
\newcommand{\aNineAstraUF}{3\xspace}
\newcommand{\pSol}{8.8\xspace}

\newcommand{\sptSol}{4.3\xspace}
\newcommand{\aNineSol}{0\xspace}
\newcommand{\pSolUF}{12.3\xspace}

\newcommand{\sptSolUF}{3.0\xspace}
\newcommand{\aNineSolUF}{3\xspace}
\newcommand{\pSolOld}{7.0\xspace}

\newcommand{\pOpusNew}{3.5\xspace}

\newcommand{\pFrontSlow}{60\xspace}
\newcommand{\pFrontWrong}{20\xspace}
\newcommand{\pUFWrong}{30\xspace}
\newcommand{\pOpenControl}{25\xspace}

\newcommand{\pFrontGameSlow}{72\xspace}

\newcommand{\pFrontRobotWrong}{22\xspace}

\newcommand{\nClosedFail}{418\xspace}
\newcommand{\nCauseSlow}{268\xspace}
\newcommand{\nCauseWrong}{103\xspace}
\newcommand{\nCauseControl}{17\xspace}
\newcommand{\nFailed}{988\xspace}
\newcommand{\nClaims}{111\xspace}
\newcommand{\pClaims}{11\xspace}
\newcommand{\nSweepLow}{15\xspace}
\newcommand{\nSweepMed}{14\xspace}
\newcommand{\nSweepHigh}{15\xspace}
\newcommand{\nSweepPer}{72\xspace}
\newcommand{\sptQwenEight}{18\xspace}
\newcommand{\sptQwenEightFast}{7\xspace}

\newcommand{\sptDeepSeek}{40\xspace}
\newcommand{\sptDeepSeekFast}{12\xspace}

\newcommand{\nTempoRuns}{2062\xspace}

\newcommand{\nTempoFull}{12\xspace}
\newcommand{\pTempoPaused}{22.9\xspace}
\newcommand{\pTempoHalf}{12.2\xspace}
\newcommand{\pTempoOne}{7.6\xspace}
\newcommand{\pTempoTwo}{0.3\xspace}

\newcommand{\nClassNative}{2\xspace}
\newcommand{\nClassSlowed}{4\xspace}
\newcommand{\nClassUnsolved}{6\xspace}

\newcommand{\nTauOneUp}{6\xspace}
\newcommand{\nTauPairs}{96\xspace}
\newcommand{\nTauPaused}{9\xspace}
\newcommand{\nTauNone}{79\xspace}
\newcommand{\nTauHalf}{2\xspace}
\newcommand{\nOpenTempoPass}{0\xspace}
\newcommand{\nOpenTempoRuns}{718\xspace}
\newcommand{\sptPaused}{5.2\xspace}
\newcommand{\sptHalf}{5.0\xspace}
\newcommand{\sptOne}{4.3\xspace}
\newcommand{\sptTwo}{3.8\xspace}
\newcommand{\apwHalf}{24\xspace}
\newcommand{\apwOne}{14\xspace}
\newcommand{\apwTwo}{8\xspace}
\newcommand{\nDomSoft}{3\xspace}
\newcommand{\nDomRobot}{9\xspace}
\newcommand{\pDomSoftPaused}{33.3\xspace}
\newcommand{\pDomSoftOne}{13.9\xspace}
\newcommand{\pDomSoftTwo}{0.0\xspace}
\newcommand{\pDomSoftHalf}{26.4\xspace}
\newcommand{\pDomRoboPaused}{19.4\xspace}
\newcommand{\pDomRoboOne}{5.6\xspace}
\newcommand{\pDomRoboTwo}{0.5\xspace}
\newcommand{\pDomRoboHalf}{7.4\xspace}



\definecolor{lwbAmber}{HTML}{E8710A}\definecolor{lwbBlue}{HTML}{2F6FDC}\definecolor{lwbGreen}{HTML}{1E8E3E}
\definecolor{lwbSoft}{HTML}{FFF6EE}
\newcommand{\lwbtag}[2]{\tikz[baseline=(t.base)]\node[fill=#1,text=white,rounded corners=2pt,inner sep=2.2pt,font=\sffamily\bfseries\scriptsize](t){#2};}
\newtcolorbox{lwbbox}[1]{enhanced,colback=lwbSoft,colframe=lwbAmber,boxrule=0.8pt,
  arc=3pt,left=5pt,right=5pt,top=3pt,bottom=3pt,fonttitle=\sffamily\bfseries\small,coltitle=white,
  colbacktitle=lwbAmber,title={#1},before skip=6pt,after skip=6pt}

\providecommand{\resfigbegin}{\begin{figure*}[t]}
\providecommand{\resfigend}{\end{figure*}}

\providecommand{\suppcodebook}{Supp.~S2}

\newif\ifworkshop
\newif\ifpreprint

\preprinttrue
\usepackage{float}
\usepackage{placeins}
\usepackage{url}
\usepackage{hyperref}
\hypersetup{colorlinks=true,linkcolor=CUANavy,citecolor=CUANavy,urlcolor=CUAAccent,
  pdftitle={LiveWorldBench: Can Frontier Agents Operate in Live and Real-time Worlds?},
  pdfauthor={Prince Zizhuang Wang, Yuding Wang, Yingtao Luo, Zelong Xu, Aojie Yuan, Xiaolin Zhou, Xueying Ding, Chenhao Liang, Haiyue Zhang, Chaorui Yao, Defu Cao, Yifu Lu, Yuhang Yao, Yiyue Qian, Yue Zhao, Xiyang Hu, Shuli Jiang}}

\makeatletter
\providecommand\@LN[2]{}
\providecommand\@LN@col[1]{}
\makeatother

\begin{document}
\thispagestyle{cuacover}
\vspace*{-4pt}
{\LARGE\scshape\raggedright LiveWorldBench: Can Frontier Agents Operate in Live and Real-time Worlds?\par}
\vspace{4pt}
\begin{center}
\newcommand{\role}[1]{{\small\sffamily\bfseries\color{CUANavy}#1}\\[2pt]}
\role{Core Contributors}
{\normalsize
Prince Zizhuang Wang\textsuperscript{1,2,*,$\dagger$},
Yuding Wang\textsuperscript{1,2,*},
Yingtao Luo\textsuperscript{1,2,*},
Zelong Xu\textsuperscript{1,4,*},
Aojie Yuan\textsuperscript{1,3,*},
Xiaolin Zhou\textsuperscript{1,5},\\
Xueying Ding\textsuperscript{1,2},
Chenhao Liang\textsuperscript{1,3},
Haiyue Zhang\textsuperscript{1,3},
Chaorui Yao\textsuperscript{1,6},
Defu Cao\textsuperscript{1,3},
Yifu Lu\textsuperscript{1,7}\par}
\vspace{3pt}
\role{Advisory Committee}
{\normalsize
Yuhang Yao\textsuperscript{1,8},
Yiyue Qian\textsuperscript{1,9},
Yue Zhao\textsuperscript{1,3},
Xiyang Hu\textsuperscript{1,5},
Shuli Jiang\textsuperscript{1,2}\par}
\vspace{4pt}
{\footnotesize *Equal contribution (first authors).\quad $\dagger$Project lead and organizer.\quad
Corresponding author: \href{mailto:princewang@cmu.edu}{\texttt{princewang@cmu.edu}}\par}
\vspace{4pt}
{\small
\textsuperscript{1}Agent Frontier Team\quad
\textsuperscript{2}Carnegie Mellon University\quad
\textsuperscript{3}University of Southern California\quad
\textsuperscript{4}University of Wisconsin--Madison\\
\textsuperscript{5}Arizona State University\quad
\textsuperscript{6}University of California, Los Angeles\quad
\textsuperscript{7}Princeton University\\
\textsuperscript{8}Independent Researcher\quad
\textsuperscript{9}University of Notre Dame\par}
\vspace{7pt}
\includegraphics[width=0.94\textwidth]{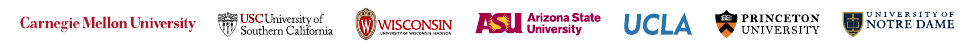}\par
\vspace{6pt}
{\small
\faGlobe\ \href{https://agentfrontierlab.org/LiveWorldBench/}{\texttt{agentfrontierlab.org/LiveWorldBench}}\qquad
\faGithub\ \href{https://github.com/agentfrontier-ai/LiveWorldBench}{\texttt{github.com/agentfrontier-ai/LiveWorldBench}}\par}
\end{center}

\begin{abstract}
AI agents increasingly act in worlds that do not wait for them, from software and games to robots: a
dispatch queue fills while the agent reads it, a conveyor keeps moving while it plans a pick, and a
match goes on while it chooses a move. Benchmarks for these agents, whether they operate computers or
control robots, almost always freeze the world between actions, and the
few that let the clock run use worlds built for the test and grade only pass or fail at a single speed.
We introduce LiveWorldBench, a benchmark that asks whether agents can operate in real time. Its tasks
run on the world's own clock in real software, real games and live robot physics, and each outcome is
checked by a task-specific verifier rather than a judge model. A gateway places every look, every
input and every world event on one clock, so tasks can also be run at several tempos and under a
paused control. We evaluate 18 configurations of frontier and open-weight models, including faster
inference tiers and a sweep of reasoning effort. Only 3.7\% of trials pass, most tasks are solved by no
configuration, and no open-weight model passes a single trial. Agents mostly fail on pace: in 60\% of
frontier trials the agent acts too late or too rarely for the world.\ifpreprint{} A tempo sweep
confirms it: on the tasks that support it, closed models pass 22.9\% of trials under the
paused control, 12.2\% at half speed, 7.6\% at native speed and 0.3\% at double speed.\fi{} Faster inference helps only models
that already decide well, and more reasoning does not help at all.
\end{abstract}

\vspace{-8pt}
{\setlength{\abovecaptionskip}{3pt}
\begin{center}
\includegraphics[width=\textwidth]{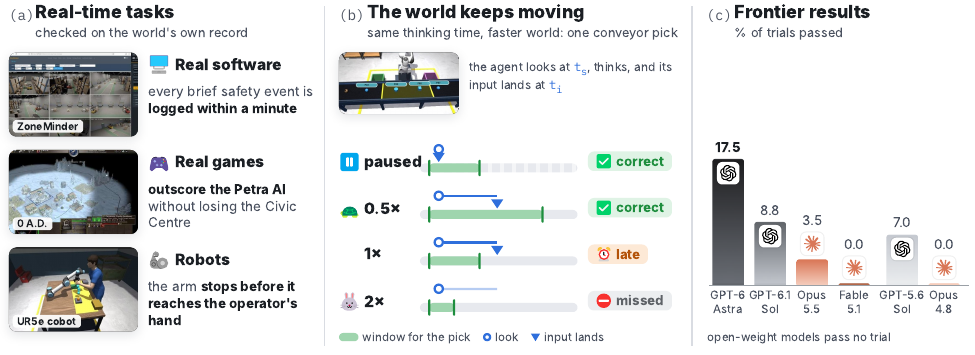}
\captionof{figure}{\textbf{\lwb evaluates whether agents can operate in real time.} (a)~Tasks run in real
  software, real games and live robot physics, and each verifier checks success criteria from the domain
  on the world's own record. (b)~The world keeps moving while the agent thinks: in a conveyor pick the
  agent looks at $t_s$ and its input lands at $t_i$; under the paused control the world waits, while at
  faster tempos the same thinking time makes the decision \emph{late} and then \emph{missed}.
  (c)~Trial pass rate of each closed model at its default configuration; the open-weight models pass
  none (\S\ref{sec:results}).}
\label{fig:concept}
\end{center}
}
\clearpage

\section{Introduction}\label{sec:intro}

AI agents now operate desktop and web software from pixels, play games and control robots.
Benchmarks such as OSWorld~\citep{xie2024osworld}, WebArena~\citep{zhou2024webarena} and
VisualWebArena~\citep{koh2024visualwebarena} for computer use, and EmbodiedBench~\citep{yang2025embodiedbench}
and BEHAVIOR-1K~\citep{li2024behavior1k} for embodied agents, have driven this progress by testing agents
inside real applications and simulated homes and checking the state they leave behind. These benchmarks
share one simplification: the world waits while the agent thinks. An agent can spend half a minute on a
single click or a single grasp, and the scene it acts on is the scene it saw.

Much of the work people now hand to agents does not wait. A dispatcher's queue keeps filling while
the dispatcher reads it, a conveyor carries the part past the arm while the operator decides, and an
opponent keeps playing while the agent chooses its move. In such work a right decision that arrives
after its window has closed is a wrong decision, and the pace is set by the world rather than by the
agent's inference time. As agents move from filling forms to supervising live systems, whether they
can keep up with the world becomes as important as whether they know what to do.

Recent work has begun to let the clock run. The closest is \rtb~\citep{tang2026realtimebench}, which
evaluates frontier agents on five-minute tasks with the wall clock as its main setting and paused and
token-based clocks as comparisons; other studies vary time pressure in text and arcade games or keep
games running while a model
plays~\citep{wen2025realtimereasoning,kang2025winfast,zhang2025videogamebench,ouyang2026gameworld,parekh2026gptnt}.
\rtb's computer tasks run in web applications written for the benchmark, its games are adapted for it,
and each task is scored once, pass or fail at the deadline, at its native speed. This leaves three
questions open. \emph{Does real-time competence hold in the software people actually use}, and beyond
the desktop in games and robots? Worlds written for a test are easy to instrument but lack the density,
latency and idiosyncrasy of released applications. \emph{Why does an agent fail?} A pass or fail at the
deadline cannot tell an agent that chose wrongly from one that chose rightly but too late. \emph{How fast
a world can an agent keep up with, and what would help?} A task run at one speed cannot say whether a
faster world breaks the agent, or whether a faster model or more reasoning would fix it.

We introduce \textbf{\lwb}, a benchmark of real-time tasks that run on the world's own clock
(Fig.~\ref{fig:concept}), built to answer these three questions in three ways:

\begin{lwbbox}{\lwb vs.\ worlds built for the test}
\small\setlength{\parskip}{3pt}
\lwbtag{lwbAmber}{1}~\textbf{Real worlds, not test worlds.} Software tasks run in released
applications pinned to a version (ZoneMinder, GNU Radio, QLC+, OBS Studio); games are played
unmodified at native speed; robots run in physics that keeps moving while the agent decides
(Fig.~\ref{fig:worlds}).

\lwbtag{lwbBlue}{2}~\textbf{Every decision on the record, not one verdict.} A gateway stamps every look and
every input on the world's clock, so each decision can be graded \emph{correct}, \emph{wrong},
\emph{late} or \emph{missed} from the logs, and each outcome is checked by a task-specific verifier on the world's record, not by a
judge model (Fig.~\ref{fig:harness}).

\lwbtag{lwbGreen}{3}~\textbf{An operating envelope, not one speed.} Tasks run at several tempos
and under a paused control, and faster inference tiers and a sweep of reasoning effort show what
actually helps an agent keep up.
\end{lwbbox}

We evaluate \nVariants{} model configurations: six frontier models, two of them also in a faster
inference tier, and six open-weight models, four of them also in a fast configuration, together with
a sweep of reasoning effort. Only \pEvalPass\% of trials pass; the best configuration passes
\pAstra\%, and most tasks are solved by none. Agents fail mostly on pace: they act too late or too rarely in \pFrontSlow\% of
frontier trials. Faster inference turns a robot handover from an occasional into a reliable pass for
the strongest models but gives the open-weight models nothing, and raising reasoning effort from low to
high leaves the pass rate flat.\ifpreprint{} Sweeping the world's tempo separates pace from skill: closed
models pass \pTempoPaused\% of trials under the paused control but \pTempoOne\% at native speed and
\pTempoTwo\% at double speed, \nClassSlowed{} tasks are passed only when the world is slowed or paused,
and \nClassUnsolved{} remain unsolved even then.\fi

\paragraph{Contributions.}
\begin{enumerate}[leftmargin=*,itemsep=2pt]
  \item \textbf{\lwb}, a benchmark of real-time tasks in released software, unmodified games and live
    robot physics rather than worlds written for the test, each checked by a task-specific verifier on
    the world's own record.
  \item \textbf{A clock-synchronized harness} that stamps every look, input and world event on one
    clock, so a task can run at several tempos and under a paused control, and each decision, not
    only the episode, can be graded \emph{correct}, \emph{wrong}, \emph{late} or \emph{missed}.
  \item \textbf{An evaluation of \nVariants{} model configurations} showing that pace, not
    understanding, is the main barrier: faster inference helps only models that already decide well,
    and more reasoning does not help.
\end{enumerate}

\section{Related work}\label{sec:related}

\begin{table}[t]
\centering
\caption{\textbf{\lwb against prior benchmarks.} \emph{Real}: the world is software, a game or a
  simulator that people actually use. \emph{Live}: the world keeps moving while the agent thinks.
  \emph{Tempos}: the same task runs at several world speeds. \emph{Per decision}: each decision's
  look and input are timed on the world's clock, so it can be graded, not only the final outcome.}
\label{tab:related}
\footnotesize
\setlength{\tabcolsep}{4pt}
\resizebox{\linewidth}{!}{%
\begin{tabular}{@{}l l cccc@{}}
\toprule
Benchmark & Domain & Real & Live & Tempos & \makecell{Per\\decision} \\
\midrule
Realtime-Bench~\citep{tang2026realtimebench} & software, games & \xmark & \cmark & \xmark & \xmark \\
RT Reasoning Gym~\citep{wen2025realtimereasoning} & games & \xmark & \xmark & \xmark & \xmark \\
Win Fast/Lose Slow~\citep{kang2025winfast} & games & \cmark & \cmark & \xmark & \xmark \\
VideoGameBench~\citep{zhang2025videogamebench} & games & \cmark & \cmark & \xmark & \xmark \\
GameWorld~\citep{ouyang2026gameworld} & games & \xmark & \cmark & \xmark & \xmark \\
GPTNT~\citep{parekh2026gptnt} & games & \cmark & \cmark & \xmark & \xmark \\
Gaia2~\citep{froger2025are} & software & \xmark & \cmark & \xmark & \xmark \\
Embodied First Exam~\citep{efe2026} & robots & \xmark & \cmark & \xmark & \xmark \\
OSWorld~\citep{xie2024osworld} & software & \cmark & \xmark & \xmark & \xmark \\
\midrule
\textbf{\lwb{} (ours)} & software, games, robots & \cmark & \cmark & \cmark & \cmark \\
\bottomrule
\end{tabular}}
\end{table}

\paragraph{Agents and their benchmarks.}
Agents that act through graphical interfaces have moved from synthetic web widgets~\citep{liu2018miniwob}
and simulated shops~\citep{yao2022webshop} to real websites~\citep{deng2023mind2web,he2024webvoyager}, self-hosted
web applications~\citep{zhou2024webarena,koh2024visualwebarena}, desktop operating
systems~\citep{xie2024osworld,bonatti2024windowsagentarena,kapoor2024omniact}, enterprise
software~\citep{drouin2024workarena,xu2024theagentcompany} and phones~\citep{rawles2024androidworld,zhang2023appagent}.
Progress has come from better grounding of pixels to
targets~\citep{yang2023setofmark,cheng2024seeclick,gou2024uground,li2025screenspotpro} and from models and
frameworks trained or built for computer
use~\citep{hong2024cogagent,wu2024osatlas,lin2024showui,agashe2024agents,qin2025uitars}. In all of these
benchmarks, as in the embodied suites discussed below, the environment waits between actions, so an agent that spends a minute on a click is
scored like one that acts at once. \lwb keeps their commitment to real software and removes the
waiting.

\paragraph{Real-time and latency-aware evaluation.}
Table~\ref{tab:related} contrasts \lwb with work that puts time pressure on agents.
\rtb~\citep{tang2026realtimebench} is the closest; we contrast it with \lwb in \S\ref{sec:intro}. Real-Time Reasoning
Gym~\citep{wen2025realtimereasoning} trades reasoning budget against reaction time in text renditions of
arcade games, Win Fast or Lose Slow~\citep{kang2025winfast} studies model size and quantization under
latency in trading and fighting games, and Gaia2~\citep{froger2025are} adds asynchronous events to
simulated mobile apps. On the agent side, asynchronous function calling~\citep{gim2024asynclm} and
fast-and-slow architectures~\citep{lin2023swiftsage,shi2025hirobot} let a model keep acting while it
thinks, and studies of overthinking show that more reasoning can hurt both efficiency and agentic
success~\citep{chen2024overthinking,cuadron2025overthinking}, which our effort sweep confirms on a live
clock. \lwb grounds real-time evaluation in real software, grades decisions as well as outcomes across
tempos, and extends it to robots.

\ifworkshop\else
\paragraph{Streaming perception.}
Online video models decide when to respond while a stream plays~\citep{chen2024videollmonline,wang2024mmduet,qian2025dispider},
and streaming benchmarks test whether they answer at the right
moment~\citep{lin2024streamingbench,li2025ovobench}. They measure perception and response timing over a
stream that the model cannot change; \lwb asks the agent to act on a world that reacts.
\fi

\paragraph{Games.}
Games are a natural test of acting under a running clock. VideoGameBench~\citep{zhang2025videogamebench}
plays 1990s console and DOS games from raw frames, GameWorld~\citep{ouyang2026gameworld} benchmarks
browser games with state-derived metrics, and GPTNT~\citep{parekh2026gptnt} pairs two agents against a
countdown in a cooperative bomb-defusal game. Other game suites pause between
turns~\citep{wu2023smartplay,paglieri2024balrog,hu2025lmgamebench} or test low-level control in
Atari~\citep{waytowich2024atarigpt}, and agents for open worlds such as Minecraft and commercial games
act through code or keyboard and mouse~\citep{fan2022minedojo,wang2023voyager,tan2024cradle}. \lwb plays
real games at native speed in a common harness that varies tempo and separates wrong decisions from
late ones.

\paragraph{Robots and continuous time.}
Robot learning suites~\citep{liu2023libero,li2024behavior1k,tao2024maniskill3,nasiriany2024robocasa} and
embodied benchmarks for multimodal models~\citep{yang2025embodiedbench,zhang2024vlabench} usually step the
simulator in lockstep with the policy, so the world waits while the model computes.
Vision-language-action models~\citep{brohan2023rt2,kim2024openvla,black2024pi0} meet the same problem at
deployment, which real-time action chunking addresses by acting while the next chunk is
inferred~\citep{black2025rtc}. VIA~\citep{hu2026via} connects coding agents to robots through a browser in
quasi-static scenes, Object Agents~\citep{han2025objectagents} dispatch robots from overhead video, and
Embodied First Exam~\citep{efe2026} evaluates shell-driven robot programs under fixed-speed clocks. \lwb
puts general-purpose agents into MuJoCo~\citep{todorov2012mujoco} physics where conveyors keep moving and
people keep reaching while the agent plans, and the agent acts only through an operator console.

\ifworkshop\else
\paragraph{Benchmark validity.}
Audits of agentic benchmarks show that verifiers often accept shortcuts, leaked state, or output of the
right form but not the substance~\citep{zhu2025agenticbench}; issue-based benchmarks validate tasks
against reference fixes~\citep{jimenez2024swebench}, and repeated trials expose unreliable agents through
pass$^k$~\citep{yao2024taubench}. Every \lwb task is calibrated against reference and flawed solutions,
tried by frontier agents with every failed trial read, and audited before it is accepted
(\S\ref{sec:construction}).
\fi

\section{The \lwb{} Benchmark}\label{sec:benchmark}

A \lwb task places an agent in a world that keeps moving, gives it the request a human supervisor
would give, and checks the outcome with a verifier that reads the world's own record. This section
states the principles every task follows (\S\ref{sec:principles}), describes the worlds
(\S\ref{sec:worlds}), the harness that puts the agent and the world on one clock (\S\ref{sec:clock}),
and how outcomes and decisions are verified (\S\ref{sec:verification}).

\subsection{Design Principles}\label{sec:principles}

\paragraph{The world does not wait.}
Unlike turn-based benchmarks, the environment's clock advances continuously while the agent observes,
reasons, and executes actions. Stochastic event schedules are governed by a controllable random seed:
agents cannot memorize fixed timestamps across episodes, yet runs sharing the same seed and tempo
expose identical event streams for controlled cross-agent comparison.

\paragraph{Real software and task-specific verification.}
Wherever real software exists, \lwb stages the task inside a version-pinned release rather than a
mock interface: a security camera wall in ZoneMinder, a software radio in GNU Radio, stage lighting in
QLC+, a broadcast mixer in OBS Studio. Each verifier checks success criteria taken from the domain,
such as service targets in a support queue, temperature and tank limits on a reactor board, price and
quantity limits in order execution, calm touchdowns in gusts, or the game's own score.

\paragraph{Verification on the world's record.}
Verifiers inspect the environment's authoritative internal state log on the world's clock—never the
agent's self-reported summary—and enforce hard safety or operational invariants continuously
throughout the episode rather than checking only the terminal screen state.

\subsection{The Worlds}\label{sec:worlds}

\begin{figure*}[t]
\centering
\includegraphics[width=\textwidth]{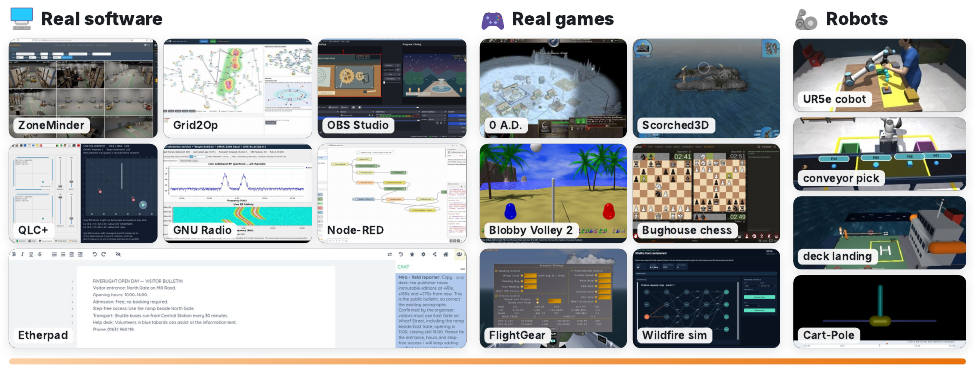}
\caption{\textbf{The worlds of \lwb}, as the agent sees them: real software, real games and robots in MuJoCo. Each frame is from a \lwb task.}
\label{fig:worlds}
\end{figure*}

\lwb comprises over 40 tasks in three arenas (Fig.~\ref{fig:worlds}).
\textbf{Real software} covers live operations such as surveillance on a camera
wall, telemetry reception, broadcast switching, stage lighting, specimen dispatch, press registration
and incident triage, in released applications such as ZoneMinder, GNU Radio, OBS Studio, QLC+,
Node-RED and Grid2Op. \textbf{Real games} are played at native resolution and
frame rate over complete matches or missions, from 0~A.D.\ and Scorched3D to Blobby Volley~2 and
bughouse chess, and are scored by the game's own objectives. \textbf{Robots}
run in MuJoCo~\citep{todorov2012mujoco}, whose physics never pauses while the agent decides, across
embodiments from a Franka Panda and an ALOHA bimanual rig to a UR5e cobot and a quadrotor; the agent
commands them through operator consoles, without privileged simulator access, to pick from a moving
conveyor, land on a heaving deck in gusts or stop an arm before it reaches a person.

\subsection{One Clock for the Agent and the World}\label{sec:clock}

\begin{figure*}[t]
\centering
\includegraphics[width=\textwidth]{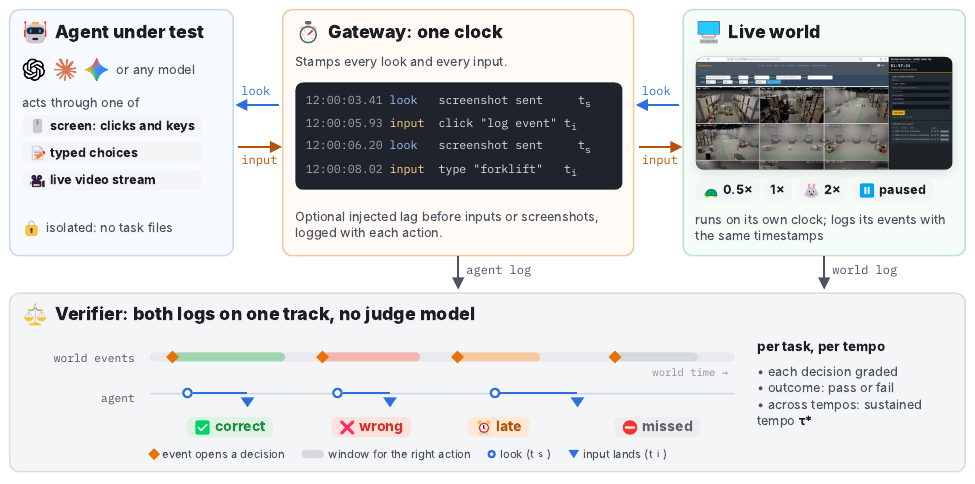}
\caption{\textbf{The evaluation harness.} The agent reaches the live world only through a gateway,
  which stamps every look (a screenshot or frame sent, $t_s$) and every input it delivers ($t_i$) on
  the world's clock. The world runs at the tempo the runner sets, or under the paused control, and logs
  its own events with the same timestamps. The verifier places both logs on one track: each event opens
  a decision with a window for the right action, and the decision can be graded \emph{correct},
  \emph{wrong}, \emph{late} or \emph{missed} without a judge model. Timeline is schematic.}
\label{fig:harness}
\end{figure*}

The agent reaches the world only through a gateway (Fig.~\ref{fig:harness}). For every decision cycle
the gateway records the Unix time $t_s$ at which the screenshot or frame the agent sees was captured,
and the time $t_i$ at which the resulting input landed in the world. The world records its own state
changes on the same clock: the set of options $O(t)$ open at each instant $t$ and the subset
$B(t)\subseteq O(t)$ that meet the task's success criteria. Because the agent chooses when and where
to look, the two logs also show what it attended to and which events it never saw.

\paragraph{Tempo and the paused control.}
Where the world allows it, a task
parameterizes its speed or event arrival rate by a tempo multiplier $\tau$, where $\tau = 1\times$
denotes the world's native pace, and runs across a sweep of tempos (typically $0.5\times$, $1\times$
and $2\times$). To anchor the sweep, such a task also runs under a \textbf{paused control}
($\tau \to 0$): the world is frozen while the agent infers and while screenshots are taken, and
advances only with the agent's actions and waits, within the task's wall-clock budget. Comparing performance under the paused control against live tempos cleanly separates
whether an agent lacks the domain competence to solve the task at all versus whether it fails solely
because the world moves while it thinks.

An agent's real-time capability on a task is summarized by its \textbf{sustained tempo} $\tau^\star$,
the fastest tempo at which it passes reliably; beyond it, the logs show what the agent drops
first and whether safety limits hold.

\paragraph{Agent interfaces.}
The same world, clock and verifier serve three kinds of agent: computer-use agents, which see
screenshots and send mouse and keyboard input from an isolated container with no access to task files;
decision models, which receive the screen's open options as a typed choice; and streaming models, which
receive a timestamped frame stream and act asynchronously. The experiments in \S\ref{sec:results} use
the first.

\subsection{Evaluation and Verification}\label{sec:verification}

Every task has its own deterministic verifier. It reads the world's authoritative log, never the
agent's summary, and checks the task's success criteria over the whole episode: hard safety and
operational limits must hold throughout, and the outcome must meet the task's targets at the end. A
trial passes only if every criterion holds. Because the gateway and the world share one clock, the
logs also support grading each decision.
For an action $a$ chosen on an observation at $t_s$ that lands at $t_i$, the decision is
\emph{correct} if $a\in B(t_i)$; \emph{wrong} if $a\notin B(t_s)$, an error of reasoning or perception
independent of speed; \emph{late} if $a\in B(t_s)$ but $a\notin B(t_i)$, the right choice made too
slowly; and \emph{missed} if a window in $O(t)$ opens and closes with no input at all. Separating late
from wrong separates thinking too slowly from thinking wrongly, which a pass or fail at the deadline
cannot do, and because the grades come from the two logs no judge model is involved.
Each input is attributed to the most recent look before it. This version reports episode outcomes;
decision-level grades are left to the next.

\section{Benchmark Construction}\label{sec:construction}

\ifworkshop
\else

\begin{figure*}[t]
\centering
\includegraphics[width=\textwidth]{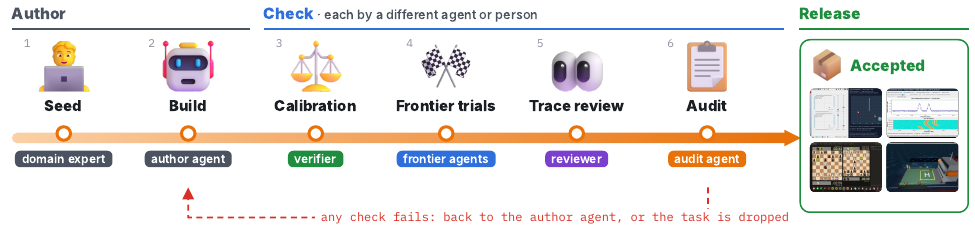}
\caption{\textbf{How every task is built and checked.} A domain expert writes the seed and an author
  agent builds the task. Four checks, each by a different agent or person, must pass before the task is
  accepted; any failure sends it back to the author agent, or drops it.}
\label{fig:pipeline}
\end{figure*}

A \lwb task has four parts: the request the agent receives, the live world it acts in, the verifier
that judges the outcome, and the intent, which states the real-time capability a pass must show.
Most defects in a task arise when two of these parts disagree: a criterion the request never states, a
world event the verifier does not see, or a pass that does not need the capability. Every task
therefore goes through the same pipeline (Fig.~\ref{fig:pipeline}), in which each role is played by a
different person or agent and none grades its own work; a task is accepted only when every step has
passed and left a record.

\paragraph{Seed.}
A domain expert writes the seed: a situation from real operations, the software or simulator it runs
in, the pace at which the world changes, and what a pass must show. The seed fixes the world's events and
the success criteria before any agent is run.

\paragraph{Build and calibration.}
An author agent then builds the task: the request, the world with its seeded event schedule and tempo control, the
verifier, a reference solution, and flawed solutions that fail for the reasons real work fails, such as
acting after the window, acting on the wrong item, or breaking a safety limit. The verifier must accept
every reference solution and reject every flawed one; a wrong verdict sends the task back, and the
check reruns on every change.

\paragraph{Frontier trials and trace review.}
Frontier agents attempt the task through its screen alone. A reviewer reads every failed trial to decide
whether the agent lacked the capability or the task got in its way, because the world broke, the
verifier misjudged, or the request was unclear; a fault of the task sends it back.

\paragraph{Audit.}
A separate audit agent checks four agreements between the parts, each with evidence from the task and
its trials: every scored criterion is stated or discoverable in the request; the facts that satisfy it
are reachable only through the interface under test; a pass shows the intended capability; and a
strong agent fails only for lack of that capability. The evaluation in \S\ref{sec:results} also passes
each recorded trial through an independent validity review, and only trials that pass it are reported.
\fi

\section{Experimental Setup}\label{sec:setup}

\paragraph{Models.}
We evaluate twelve models in \nVariants{} configurations. The closed models are four current frontier
models (GPT-6 Astra, GPT-6.1 Sol, Claude Opus 5.5 and Claude Fable 5.1) and two predecessors (GPT-5.6
Sol and Claude Opus 4.8); GPT-6 Astra and GPT-6.1 Sol are also run in their Ultrafast inference tier.
The open-weight models are Gemma 4, Qwen3-VL, Qwen3.8 27B, Qwen3.5 27B, GLM 5.3 Flash and DeepSeek
V4.1 Flash, which runs with a Qwen3-VL 4B model that describes its screenshots (we report the combined
system); the last four are also run in a fast configuration with reasoning turned off or set low. All
configurations use the same harness and the computer-use interface of \S\ref{sec:clock}: screenshots
in, mouse and keyboard actions out, through the gateway.

\paragraph{Tasks and trials.}
The evaluation covers the tasks whose trials have all passed an independent review of outcome validity,
in all three arenas. Each configuration
gets three trials per task, each within the task's time limit. A separate
sweep runs the six closed models at low, medium and high reasoning effort on four tasks (bughouse,
plant alarms, pursuit relay and support triage), three trials each.

\ifpreprint
\paragraph{Tempo sweep and paused control.}
The tempo study uses the \nTempoFull{} tasks whose worlds support every setting: the paused control and
0.5$\times$, 1$\times$ and 2$\times$ native speed (robots also 1.5$\times$). All \nVariants{} configurations
run them, the closed ones at every setting and the open-weight ones at 0.5$\times$ and paused, for
\nTempoRuns{} audited trials, three per setting. Under the paused control the world is frozen while the
model infers and while screenshots are taken, and advances only with actions and waits, within the
task's finite wall-clock budget, so it removes the cost of thinking but not the time limit. An agent's
sustained tempo $\tau^\star$ on a task is the fastest live tempo at which it passes all three trials,
having also passed all three at every slower tempo.
\fi

\paragraph{Metrics.}
A trial passes only if the verifier accepts every criterion. We report trial pass rates with 95\%
Wilson intervals~\citep{wilson1927probable} and the tasks passed in all three trials, as in
pass$^k$~\citep{yao2024taubench}; refusals count as failures. Latency is the
recorded interaction time of a trial divided by its model turns, which includes harness and GUI waits as
well as inference, available for the tasks whose runs record their duration. Coding agents assigned each failed trial one primary cause from a fixed codebook,
using its summary, its sampled actions and its counts (\suppcodebook), and noted whether its final account
claimed success.

\section{Results and Analysis}\label{sec:results}

\ifworkshop\else
\resfigbegin
\centering
\includegraphics[width=\textwidth]{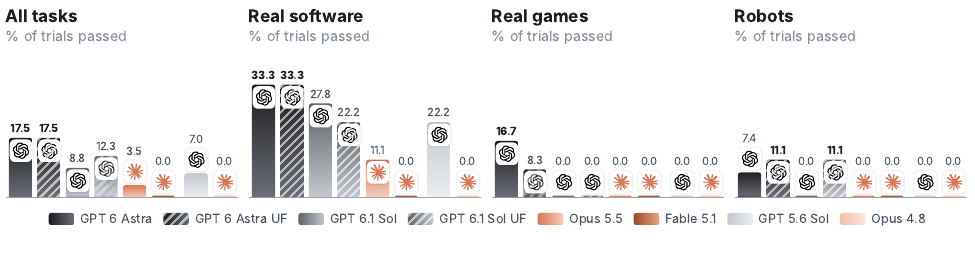}
\caption{\textbf{Trial pass rate of each closed model}, over all tasks and by domain. Each bar
  carries its provider's logo and colour, deep for current models and light for their predecessors;
  hatched bars are the Ultrafast inference tier. The open-weight models pass no trial
  (Fig.~\ref{fig:trials}).}
\label{fig:pass}
\resfigend
\fi

\paragraph{Overall.}
No configuration passes a quarter of its trials (\ifworkshop\else\ifpreprint Fig.~\ref{fig:pass}; per configuration in App.~\ref{supp:configs}\else Figs.~\ref{fig:pass} and~\ref{fig:trials}\fi\fi).
GPT-6 Astra leads at \pAstra\% (95\% CI \ciAstra\%), as does its Ultrafast tier; GPT-6.1 Sol passes
\pSol\% and \pSolUF\% in its Ultrafast tier, GPT-5.6 Sol \pSolOld\% and Claude Opus 5.5 \pOpusNew\%.
Claude Opus 4.8 and Claude Fable 5.1 pass no trial, and none of the open-weight configurations passes a
single trial (95\% upper bound 6\% each). Over all configurations \pEvalPass\% of trials
pass, and only four tasks are passed at all: support triage and plant
alarms in real software, pursuit relay among the games, and intercept-handover among the robots. Real
software is the most tractable domain (\pSoftPass\% of trials), ahead of robots (\pRobotPass\%) and
games (\pGamePass\%). The tasks that are passed are two consoles that ask for a few discrete decisions
per minute, a pursuit game and a gantry handover; no configuration passes a task of continuous control,
such as balancing a cart-pole, returning a volleyball or landing a drone in gusts.

\subsection{Failure Analysis}\label{sec:failures}

\paragraph{Pace is the wall.}
Of the \nClosedFail{} failed trials of the closed models, \nCauseSlow{} fail first because the agent
acts too late or too rarely for the world (Fig.~\ref{fig:causes}, left); across all closed-model trials
this is the primary outcome in \pFrontSlow\%, and in \pFrontGameSlow\% of those in games. The agents
usually describe a sensible plan in their own accounts and then act after its window has closed. A
cart-pole episode ends about a second after Start, before a second screenshot has returned; a
volleyball crosses the court faster than one look-and-act cycle; a fire sector burns while the agent is still
reading the crew table.

\resfigbegin
\centering
\includegraphics[width=\textwidth]{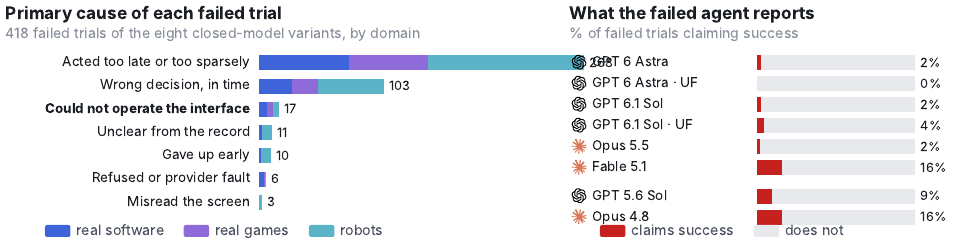}
\caption{\textbf{Why closed models fail.} \emph{Left:} the primary cause of each of the \nClosedFail{}
  failed trials of the eight closed-model configurations, coded from its record, by domain.
  \emph{Right:} the share of each configuration's failed trials whose final account claims success.}
\label{fig:causes}
\resfigend

\paragraph{In time, but wrong.}
\nCauseWrong{} closed-model failures come from decisions made in time but wrong: landing a drone into a
gust instead of waiting for a calm spell, stopping a cobot too often or at the wrong moment, drifting a
gantry into a safety fault, or losing the board while attacking. Wrong decisions grow as pace is met:
they are the primary outcome of \pUFWrong\% of Ultrafast trials against \pFrontWrong\% of trials at
default speed, and of \pFrontRobotWrong\% of closed-model trials with robots.

\paragraph{The interface is not the obstacle for closed models.}
Only \nCauseControl{} of their \nClosedFail{} failures come from being unable to operate the software.

\paragraph{Failed agents report success.}
\pClaims\% of all failed trials end with an account that claims success (\nClaims{} of \nFailed{}).
The predecessors claim it most often among the closed models (Fig.~\ref{fig:causes}, right), and some
accounts describe a whole shift after one or two model turns. Grading from the world's record, not from
the agent's account, is what keeps these trials from counting.

\subsection{Speed and Reasoning}\label{sec:speed}

\paragraph{Faster inference helps only models that already decide well.}
The Ultrafast tier cuts GPT-6 Astra from \sptAstra\,s to \sptAstraUF\,s per model turn and GPT-6.1 Sol
from \sptSol\,s to \sptSolUF\,s (Fig.~\ref{fig:speed}, left). On the tasks with recorded durations their passes rise
from \aNineAstra{} to \aNineAstraUF{} and from \aNineSol{} to \aNineSolUF{}, all of the gain on
intercept-handover, which both Ultrafast configurations pass in every trial: the same model, making the
same kind of decisions, only faster. The fast configurations of the open-weight models cut their
latency as much or more (Qwen3.8 27B from \sptQwenEight\,s to \sptQwenEightFast\,s, DeepSeek V4.1 Flash
from \sptDeepSeek\,s to \sptDeepSeekFast\,s) and still pass nothing; for three of the four, failures move
from acting too late towards deciding wrongly or misreading the screen.

\resfigbegin
\centering
\includegraphics[width=\textwidth]{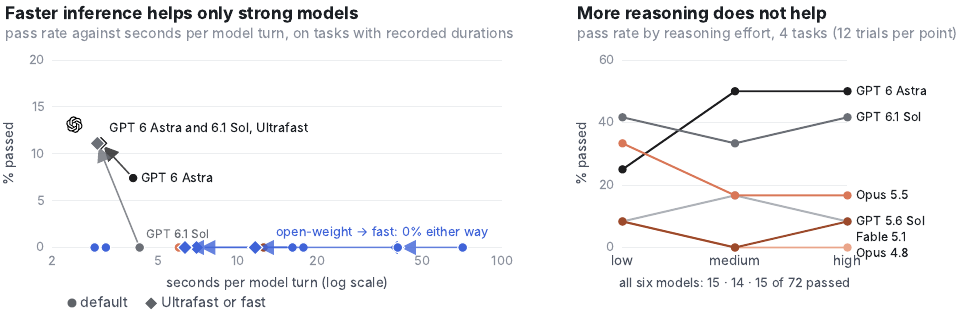}
\caption{\textbf{Speed and reasoning.} \emph{Left:} pass rate against measured seconds per model turn on
  the tasks with recorded durations; arrows go from each model's default configuration to its
  Ultrafast or fast one. \emph{Right:} pass rate of the six closed models at low, medium and high
  reasoning effort on four tasks (bughouse, plant alarms, pursuit relay, support triage).}
\label{fig:speed}
\resfigend

\paragraph{More reasoning does not help.}
Raising reasoning effort from low to medium to high leaves the closed models' passes on the four sweep
tasks at \nSweepLow{}, \nSweepMed{} and \nSweepHigh{} of \nSweepPer{} (Fig.~\ref{fig:speed}, right).
Only GPT-6 Astra gains, from 3 to 6 passes; Claude Opus 5.5 does best at low effort (4 passes, against 2
at medium and high), and refusals appear only at medium and high effort. On a live clock, extra thinking
time is spent while the world moves on.

\ifpreprint
\subsection{Tempo and the Paused Control}\label{sec:tempo-results}

\paragraph{Faster worlds, fewer passes.}
The pass rate of the closed configurations falls steadily as the world speeds up: \pTempoPaused\% under
the paused control, \pTempoHalf\% at 0.5$\times$, \pTempoOne\% at native speed and \pTempoTwo\% at
2$\times$ (Fig.~\ref{fig:tempo}, left). No configuration passes more trials at a faster tempo. Slowing
the world rescues models that cannot keep up at all: Claude Opus 4.8 passes none of these trials at
native speed but 19.4\% under the paused control. The Ultrafast tiers track their default models closely.

\resfigbegin
\centering
\includegraphics[width=\textwidth]{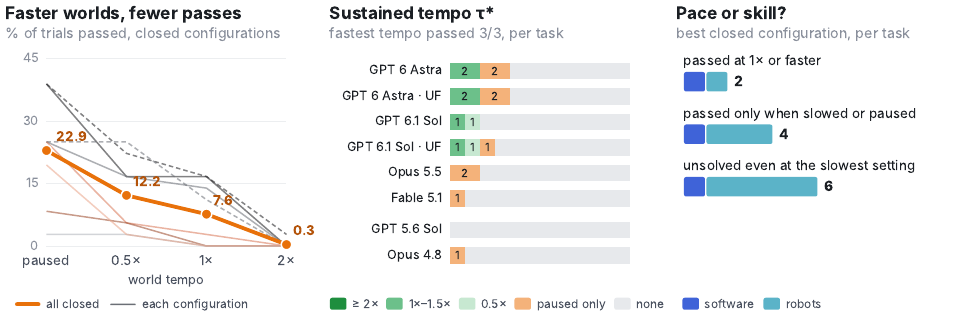}
\caption{\textbf{Tempo and the paused control} on the \nTempoFull{} tasks that support every setting. \emph{Left:} pass rate of each closed configuration
  (thin lines; dashed: Ultrafast) and of all of them together (thick) under the paused control and at
  0.5$\times$, 1$\times$ and 2$\times$ native speed.
  \emph{Middle:} each configuration's sustained tempo $\tau^\star$ per task, the fastest
  tempo passed in all three trials and at every slower tempo. \emph{Right:} tasks by whether
  some closed configuration passes it at native speed, only when slowed or paused, or not at all.}
\label{fig:tempo}
\resfigend

\paragraph{Sustained tempo.}
Of the \nTauPairs{} configuration--task pairs, \nTauOneUp{} sustain native speed, \nTauHalf{} only half
speed, \nTauPaused{} are passed reliably only under the paused control, and \nTauNone{} have no sustained
tempo at all (Fig.~\ref{fig:tempo}, middle). No pair sustains 1.5$\times$ or 2$\times$. GPT-6 Astra, in
both tiers, sustains the most tasks; GPT-5.6 Sol sustains none.

\paragraph{Pace or skill?}
The sweep shows which failures come from the clock. Of the \nTempoFull{} tasks, \nClassNative{} are passed
by some closed configuration at native speed, \nClassSlowed{} only when the world is slowed or paused, and
\nClassUnsolved{} not even at the slowest setting (Fig.~\ref{fig:tempo}, right). The pace-limited tasks
are mostly robots, such as picking from a moving conveyor or recalling packs from a moving belt, where
a single look-and-act cycle outlasts the window.\footnote{On the conveyor and handover tasks, meeting
the published target can include one guessed sub-decision alongside correct remaining work.} The tasks that stay unsolved, such as co-carrying a board
or feeding a person, fail on skill as well as pace: even a frozen world does not give the agent the
control it needs. Open-weight configurations pass \nOpenTempoPass{} of \nOpenTempoRuns{} trials at half
speed and under the paused control, so slowing the world does not rescue them either.
\fi

\subsection{Why Open-Weight Models Fail}\label{sec:open}

All six open-weight models fail every trial, at default and fast settings alike
(\ifpreprint Fig.~\ref{fig:pass} and App.~\ref{supp:configs}\fi). Most never get the interface under control: \pOpenControl\% of their trials at
default settings fail first on operating the software, through malformed or unparsed actions, clicks on
the wrong coordinates, or the same click repeated. Qwen3-VL fails this way in 81\% of its trials and
Gemma 4 gives up early in 37\%. The others are simply too slow: GLM 5.3 Flash takes a median of 71\,s per
model turn and acts too late in 95\% of its trials.

\FloatBarrier
\section{Limitations and Conclusion}\label{sec:conclusion}

\paragraph{Limitations.}
Robot worlds are simulated, and three trials per task separate only clear differences. Failure causes are coded by agents, and latency is measured only where
durations are recorded. \ifpreprint The results use one interface; the tempo sweep shows which tasks are limited by pace, and
decision-level grades, which the logs support but this version does not report, will show which
decisions arrive late rather than wrong. \fi Two further studies are in progress and will appear in the next version: a sweep of
reasoning effort crossed with inference speed for the same models, and models built for low-latency
decisions, namely the OpenAI Decisions API, GPT Realtime and Jev System-1 models, run through the
typed-choice and streaming interfaces of \S\ref{sec:clock}.

\paragraph{Conclusion.}
We introduced \lwb, a benchmark of real-time tasks in real software, real games and live robot physics,
checked on the world's own record. Current agents fail mostly on pace: faster inference helps only those
that already decide well, and more reasoning does not help.

\clearpage
\bibliography{refs}
\bibliographystyle{iclr2027_conference}

\clearpage
\appendix
\ifpreprint
\section{Results by Configuration}\label{supp:configs}
\resfigbegin
\centering
\includegraphics[width=\textwidth]{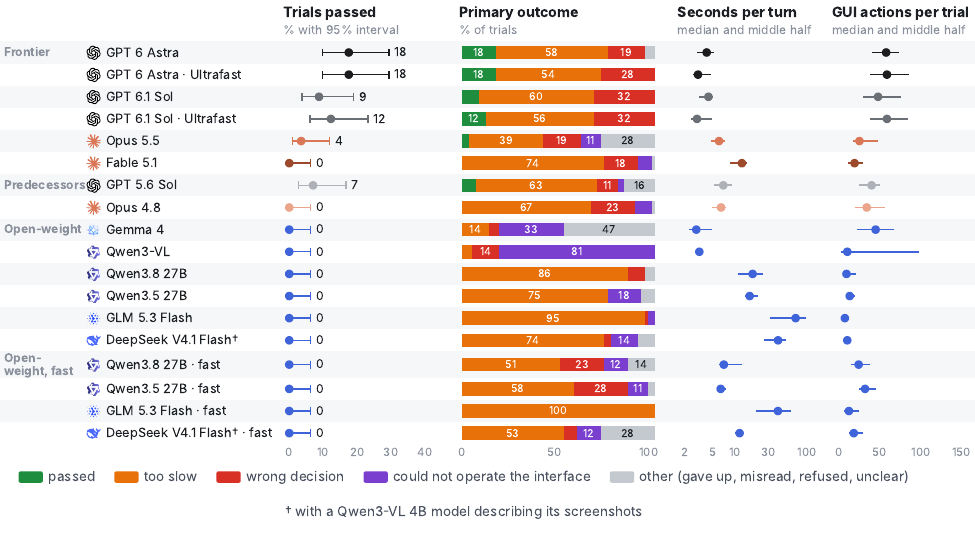}
\caption{\textbf{How every configuration's trials go:} pass rate with its 95\% Wilson interval; the
  primary outcome of each trial; seconds per model turn, measured on the tasks with recorded
  durations; and GUI actions per trial.}
\label{fig:trials}
\resfigend

Fig.~\ref{fig:trials} gives, for every configuration, the pass rate with its 95\% Wilson interval,
the primary outcome of each trial, the seconds per model turn and the GUI actions per trial.
\fi

\section{Tempo Sweep Analysis}\label{supp:tempo}

\begin{figure*}[t]
\centering
\includegraphics[width=\textwidth]{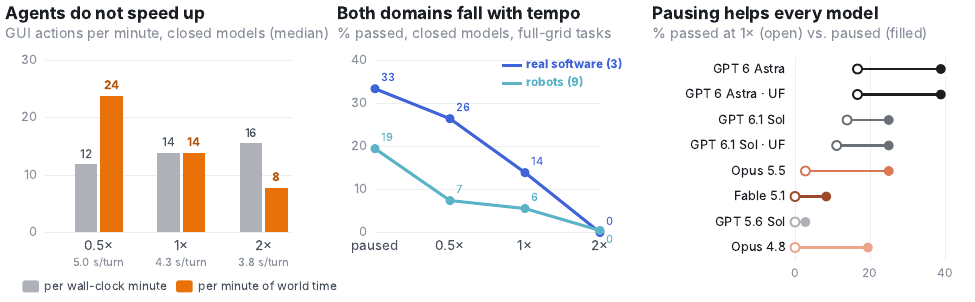}
\caption{\textbf{Why faster worlds defeat the agents.} Closed configurations on the \nTempoFull{} tasks run
  at every tempo. \textit{Left:} agents act at the same wall-clock rate whatever the tempo, so the actions
  they spend per minute of world time fall as the world speeds up. \textit{Middle:} pass rate by domain.
  \textit{Right:} each model's pass rate at native speed (open) and under the paused control (filled).}
\label{fig:supp-tempo}
\end{figure*}

\paragraph{Agents do not adapt their pace to the world.}
If an agent could trade deliberation for speed when the world speeds up, its action rate would rise
with tempo. It does not (Fig.~\ref{fig:supp-tempo}, left). The median model turn shortens only from
\sptHalf\,s at 0.5$\times$ to \sptOne\,s at 1$\times$ and \sptTwo\,s at 2$\times$ (\sptPaused\,s
paused), and the agents issue 12--16 GUI actions per wall-clock minute at every tempo. Measured in
the world's own time, the agent's budget therefore collapses: \apwHalf{} actions per world-minute at
0.5$\times$, \apwOne{} at native speed and \apwTwo{} at 2$\times$. Doubling the tempo halves the number
of decisions the agent gets to make per unit of world change, and the agents do not compensate by
thinking less per turn.

\paragraph{The fall holds in every domain.}
Software consoles and robots both lose most of their passes between the paused control and 2$\times$
(Fig.~\ref{fig:supp-tempo}, middle): the \nDomSoft{} full-grid software tasks fall from
\pDomSoftPaused\% paused to \pDomSoftHalf\% at 0.5$\times$, \pDomSoftOne\% at 1$\times$ and
\pDomSoftTwo\% at 2$\times$, and the \nDomRobot{} robot tasks from \pDomRoboPaused\% to \pDomRoboHalf\%,
\pDomRoboOne\% and \pDomRoboTwo\%. The shapes differ. Software degrades gradually, because a console
asks for a few discrete decisions per minute and a slower world leaves more of them in time. Robots
lose most of their passes already at 0.5$\times$, because a control window that outlasts one
look-and-act cycle only when the world is frozen is still too short at half speed.

\paragraph{Pausing helps every model, but not equally.}
Every closed configuration passes at least as many trials paused as at native speed
(Fig.~\ref{fig:supp-tempo}, right). The gap is widest for the Claude models: Claude Opus 5.5 passes
25.0\% paused against 2.8\% at 1$\times$, and Claude Opus 4.8 19.4\% against none, so most of their
failures at native speed are failures of pace. GPT-6 Astra keeps the most at native speed (16.7\% against
38.9\% paused) and its Ultrafast tier matches it, which suggests the remaining gap is not inference
latency alone but the number of turns a task needs. GPT-5.6 Sol and Claude Fable 5.1 stay low even paused,
so for them skill, not pace, is the binding limit. The paused control thus separates the two causes
that the live evaluation conflates.

\section{Failure Analysis}\label{supp:codebook}

\paragraph{Codebook.}
Each failed trial is assigned one primary cause from its summary, its sampled actions, its operation
and rejection counts, and its duration where recorded: \emph{too slow} (a sensible plan, but inputs too
late or too sparse for the world), \emph{wrong decision} (in time but wrong target, priority or timing,
or an unsafe action), \emph{could not operate the interface} (malformed or unparsed actions, clicks on
the wrong coordinates, repeated clicks that change nothing), \emph{gave up early}, \emph{misread the
screen}, \emph{refused or provider fault}, and \emph{unclear} when the record does not settle it. A trial
is also flagged when its final account claims a success the verifier did not grant.

\begin{figure*}[t]
\centering
\includegraphics[width=\textwidth]{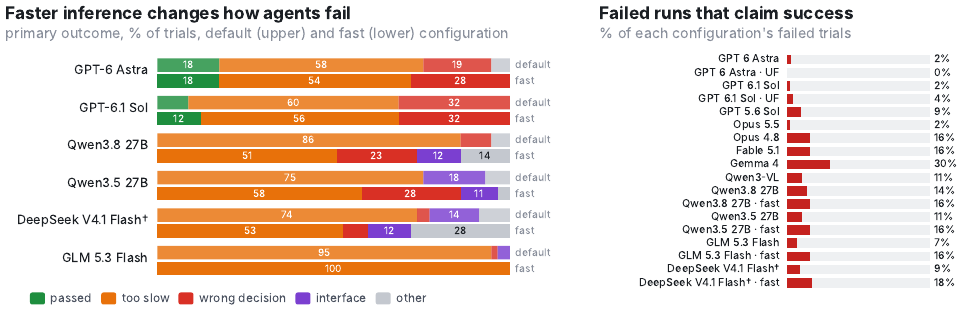}
\caption{\textbf{How faster inference and self-reports change the picture.} \textit{Left:} primary
  outcome of every trial for the six models run in a default and a fast configuration. \textit{Right:}
  share of each configuration's failed trials whose final account claims success.}
\label{fig:supp-failure}
\end{figure*}

\paragraph{Faster inference moves failures from pace to judgement.}
Fig.~\ref{fig:supp-failure} (left) pairs each model's default and fast configuration on the same tasks.
For the closed models the fast tier leaves the share of late trials almost unchanged (GPT-6 Astra 58\%
to 54\%, GPT-6.1 Sol 60\% to 56\%), while the wrong decisions of
GPT-6 Astra grow from 19\% to 28\%: an agent that arrives in time more often must also decide well more
often. The open-weight models show the same shift more sharply. Turning reasoning off cuts late
trials of Qwen3.8 27B from 86\% to 51\% and of DeepSeek V4.1 Flash from 74\% to 53\%, but the freed
trials become wrong decisions (Qwen3.8 9\% to 23\%), interface failures or misreadings (23\% of
DeepSeek's fast trials), not passes. GLM 5.3 Flash is too slow in either configuration. Speed is necessary
but, without better decisions, not sufficient.

\paragraph{Success claims track weakness, not speed.}
Claims of success on failed trials are rare for GPT-6 Astra, GPT-6.1 Sol and Claude Opus 5.5 (at most
4\% of their failures, in either tier) and common for the weaker models (Fig.~\ref{fig:supp-failure},
right): 16\% for Claude Opus 4.8 and Claude Fable 5.1 and 30\% for Gemma 4. The fast configurations
of the open-weight models claim success more often than their default ones, as if less deliberation
also means less checking of the outcome. Some accounts describe a whole shift after one or two model
turns; one support-triage trial reports ``handed off security reports and other urgent chats to
specialists (all 8 handoffs used)'' when the world's record shows otherwise. Grading on the world's
record is what keeps such trials from counting.

\paragraph{What the failures look like.}
The audits quote the agents' own accounts, which show the same pattern across very different worlds:
the agent understands the task and loses to the clock.
\begin{itemize}[leftmargin=*,itemsep=1pt,topsep=2pt,label={--}]
\item \emph{The world ends before the second look.} Cart-pole: ``before I could send any command, the
  pole tipped past the $\pm$0.2\,rad limit.'' Blobby volleyball: ``at native 75 FPS the ball traverses
  the full court faster than my observe-think-act loop ($\sim$4\,s per cycle).''
\item \emph{The world moves while the agent deliberates.} Pursuit relay (Claude Opus 4.8): ``E1 was
  already chasing and closed the 2-cell gap to my position while I was deliberating.'' Web
  registration (Claude Opus 4.8): ``my computed settings were repeatedly invalidated by the next
  transition before I could press Apply.''
\item \emph{The agent's loop is slower than the world's refresh.} Market making (Claude Fable 5.1):
  ``effective action latency ($\sim$20 market seconds per operation) exceeds the 8-second quote
  refresh.'' Stage lighting (Claude Opus 5.5): ``My aim kept lagging behind the moving presenters.''
\item \emph{Robots outrun a single look-and-act cycle.} Tote recall: ``the belt advanced packs past the
  arm's reach before I could identify and click their markers.'' Toss-catch: ``I only saw the lamp after
  release.'' Cobot (Claude Opus 5.5): ``At least two stops \dots\ took effect only after the operator had
  already pulled back.'' Assisted feeding (Claude Opus 5.5): ``The person gives up on a bite within a
  few seconds.''
\item \emph{Triage under a moving clock.} Wildfire (GPT-6.1 Sol): ``Sector 1's four protected assets
  burned before any firelines were completed.''
\end{itemize}

\section{Reasoning-Effort Sweep}\label{supp:sweep}
\begin{table}[h]
\centering
\small
\begin{tabular}{@{}lcccc@{}}
\toprule
Model & Low & Medium & High & Default \\
\midrule
GPT-6 Astra & 3 & 6 & 6 & 8 \\
GPT-6.1 Sol & 5 & 4 & 5 & 5 \\
GPT-5.6 Sol & 1 & 2 & 1 & 4 \\
Claude Opus 5.5 & 4 & 2 & 2 & 2 \\
Claude Opus 4.8 & 1 & 0 & 0 & 0 \\
Claude Fable 5.1 & 1 & 0 & 1 & 0 \\
\midrule
All six & \nSweepLow & \nSweepMed & \nSweepHigh & 19 \\
\bottomrule
\end{tabular}
\caption{\textbf{Passed trials of 12} on the four sweep tasks (bughouse, plant alarms, pursuit relay,
  support triage), by reasoning effort. Default: the main evaluation's configuration on the same tasks.}
\label{tab:sweep}
\end{table}
\paragraph{More thinking is not more passing.}
Across the six closed models, passes on the four sweep tasks are flat in effort (\nSweepLow{},
\nSweepMed{} and \nSweepHigh{} at low, medium and high, Table~\ref{tab:sweep}). Only GPT-6 Astra
improves with effort, from 3 to 6 passes, and it still passes more at its default setting. Claude Opus
5.5 and GPT-6.1 Sol do best or equally well at low effort, and Claude Opus 4.8 and Claude Fable 5.1 pass
almost nothing at any effort. On a live clock the time spent on longer reasoning is time in which the world
keeps moving, so the gains a model would make from deliberation on a static task are spent on lateness.

\end{document}